\documentclass[10pt,twocolumn,letterpaper]{article}

\usepackage[algorithms]{wacv}      

\usepackage{xspace}
\usepackage[listofformat=parens, justification=centering, subrefformat=subparens]{subfig}
\usepackage{amsmath,amssymb}
\usepackage{framed,multirow,tabularx}
\usepackage[point]{fltpoint}
\usepackage{textcomp}
\usepackage{ifthen}
\usepackage{latexsym}
\usepackage{enumerate}
\usepackage{enumitem}
\usepackage{dblfloatfix} 

\usepackage{pifont}
\DeclareGraphicsExtensions{.pdf,.jpg,.png}
\graphicspath{{./images/}}

\newcolumntype{C}{X<{\centering}}

\definecolor{lightgreen}{rgb}{0.67, 0.88, 0.69}
\definecolor{darkgreen}{rgb}{0,0.55,0}
\definecolor{linkcolor}{rgb}{0,0,.65}

\newcommand\Caption[3][]{\caption[#2]{\label{#1}\textsc{#2}.\small#3}}

\newcommand{\secref}[1]{Sec.~\ref{#1}\xspace}
\newcommand{\figref}[1]{Fig.~\ref{#1}\xspace}
\newcommand{\subfigref}[1]{Fig.~\subref{#1}}
\newcommand{\tabref}[1]{Tab.~\ref{#1}\xspace}

\newcommand\T{\ensuremath{^\mathrm{T}}}

\definecolor{wacvblue}{rgb}{0.21,0.49,0.74}
\usepackage[pagebackref,breaklinks,colorlinks,allcolors=wacvblue,bookmarks=false]{hyperref}

\def\wacvPaperID{2307} 
\def\confName{WACV}
\def\confYear{2026}

\title{Gaining Trust in Automatic Face Recognition through Visualization}

\author{
Xinyi Zhang, Agnar Pétursson, Manuel G\"unther\\
Department of Informatics\\
University of Zurich\\
\texttt{\small \{xinyi.zhang,agnar.petursson,manuel.guenther\}@uzh.ch}
}

\begin{document}
\maketitle
\begin{abstract}
Deep learning has revolutionized automatic Face Recognition (FR), and modern FR systems are already employed for different areas of application.
Understanding which input regions are exploited by FR models to compute the similarity between two facial images is crucial for improving model explainability and user trust.
In this work, we investigate Class Activation Mapping (CAM) techniques in face verification, and extend them to cosine-based similarity measures.
We analyze the behavior of five pre-trained FR networks under various challenging conditions, including occlusions, pose variations, and resolution differences.
We demonstrate that FR networks consistently focus on the same facial regions in both gallery and probe images, even under occlusions or large pose changes.
Additionally, we extend our visualization to face templates, which allows investigating the contribution of different types of images in them.
Particularly, we investigate combining frontal and profile faces, as well as faces of various resolutions into probe templates.
We show that the contribution of profile and low-resolution faces increase with the complexity of the pre-trained network.
Especially, we provide evidence that for the largest face recognition model, profile faces are more important than frontal faces, and the contribution of very-low resolution faces is on par with high-resolution faces.
Our source code will be provided upon acceptance.
\end{abstract}

\section{Introduction}
\label{sec:intro}
\begin{figure}[!t]
  \newcommand\img[1]{\includegraphics[width=1.3cm]{#1}}
  \centering
  \subfloat[Occlusions, Resolution, Pose]{\label{fig:image-visualization}
    \begin{tabular}{@{}c@{}c@{\ }c@{}c@{\ }c@{}c@{}}

      \img{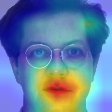} &
      \img{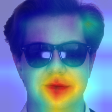} &

      \img{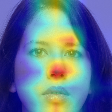} &
      \img{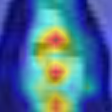} &

      \img{images/CFP/pos_52_g} &
      \img{images/CFP/pos_52_p} \\[-.5ex]

      \img{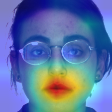} &
      \img{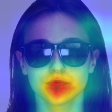} &

      \img{images/SCface/far_neg_44_g} &
      \img{images/SCface/far_neg_44_p} &

      \img{images/CFP/neg_1_g} &
      \img{images/CFP/neg_1_p}
    \end{tabular}
  }

  \subfloat[Template-to-Template Comparison]{\label{fig:template-visualization}
    \begin{tabular}{@{}c@{\,}c@{\,}c@{\,}c@{}}
      \img{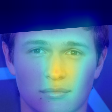} &
      \img{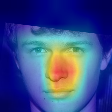} &
      \img{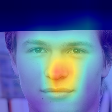} &
      \img{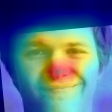} \\[-.5ex]

      \img{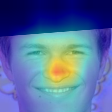} &
      \img{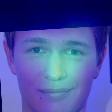} &
      \img{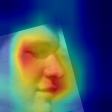} &
      \img{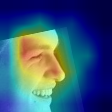}
    \end{tabular}
  }

  \Caption[fig:teaser]{Visualizing Face Comparisons}{
    This figure shows examples of the differences in HiResCAM attribution maps.
    In \subref*{fig:image-visualization} we compare images across occlusions, image resolution and pose, showing positive pairs in the top row, and negative pairs in the bottom row, when using a network (\textbf{DaliFace-ResNet100}) that can handle all these variations.
    We can generally observe a large overlap between the facial features in both images within each pair.
    In \subref*{fig:template-visualization} we show the contributions of different faces in a face template extracted by \textbf{AdaFace-Resnet-100}.
    The second template (bottom row) includes both frontal and profile images.
    Even though the first template (top) includes only frontal faces, the contribution of profile faces in the second template is high.
  }

\end{figure}

Automatic Face Recognition (FR) has gained traction in the last decades, and algorithms have matured to a stage where they surpass human capabilities \cite{otoole2007surpass}.
Modern FR systems based on deep learning \cite{wang2021survey} use specialized loss functions that enforce discriminative embeddings \cite{meng2021magface,deng2022arcface,kim2022adaface}.
Such models have large amounts of learnable parameters, optimized on huge sizes of facial image data \cite{zhu2021webface260m}.

Despite its success and existing applications, deep FR behaves as a black box that is too complex to be analyzed in detail, which limits trust in their application.
\citet{hupont2022landscape} define \emph{transparency} as well as \emph{human oversight and agency} of such algorithms as two of seven pillars to consider when designing face processing systems.
Due to the complexity of modern deep network topologies, the first goal of \emph{transparency} is unlikely to be reached in the near future -- if at all.
However, \emph{explainability} techniques such as visualization mechanisms can be used to support human operators to gain trust.
Unfortunately, only few works have addressed explainability in FR, mainly by developing new methods \cite{lu2024corrrise} and comparing pairs of the same identity.

Most explainability methods from the literature are defined for classification tasks, including  Class Activation Mapping (CAM) techniques \cite{zhou2016cam} and their gradient-based extensions \cite{selvaraju2017gradcam,draelos2020hirescam}.
In this paper, we employ Grad-CAM techniques for image attribution that we extend to deep FR systems, which use transfer learning and cosine similarity \cite{wang2018cosface} to compute similarities between an enrolled gallery template and a probe template.

Our main hypothesis is: \emph{When comparing two facial images, reliable features are exploited}.
In particular, we reveal that attribution maps of gallery and probe images are similar for a \emph{positive} comparison, \ie, when both come from the same person, and only slightly less similar for \emph{negative} pairs comparing faces from different people.
We show that this holds across various variations between a controlled gallery face and probe images, including partial occlusions, non-frontal poses, or low resolution, as long as the employed network can handle such variations.

Additionally, we show that the contributions of profile and low-quality samples in face templates differ between networks of different depths.
While smaller networks rely more on high-resolution frontal faces, deeper topologies can exploit a comparable amount of information from low-resolution images, and profile faces are even more important than frontals, even when the gallery template is solely based on high-resolution frontal images.

\noindent In summary, the contributions in this paper are:
\begin{itemize}
  \item We provide a theoretical analysis Grad-CAM-based visualizations for cosine-based similarities between faces, and extend them to template-based systems.
  \item We investigate five pre-trained FR networks in the presence of occlusions, poses, and small resolutions.
  \item We test our hypothesis that networks use specific regions of the input image for comparing facial images, which depend on the conditions of the probe sample, and are very similar across gallery and probe.
  \item We show that the contribution of low-resolution and profile faces in face templates increase with the depth of network topologies.
\end{itemize}

\section{Background}
\label{sec:formatting}

\subsection{Deep Face Recognition}
Usually, a deep network is trained on a large-scale dataset containing millions of images showing hundreds of thousands of celebrities \cite{wang2021survey}.
Then this network is transferred as a feature extractor in FR systems on the specified testing data, which comes from identities that differ from those used during training.
Specifically, the FR system $\varphi = F(x)$ extracts embeddings $\varphi$ for each input image $x$.
An intermediate step in this feature extraction pipeline computes the feature map $f^c[k]$ for channels $c\in\{1,\ldots,C\}$ computed through many locations $k$ in the map.
This map is then aggregated -- modern FR networks use flattening operations -- and fed into a fully-connected layer to produce embeddings:
\begin{equation}
    \label{eq:features}
    \varphi = \mathbf W \cdot f^c[k]\,.
\end{equation}

In a verification or authentication task, such embeddings are extracted for a pair of gallery $\varphi_g = F(x_g)$ and probe images $\varphi_p = F(x_p)$.
If several faces $X=\bigl\{x^n \mid n=1,\ldots,N\bigr\}$ from the same identity are available, they are combined into face templates $\Phi$:
\begin{equation}
    \label{eq:template}
    \Phi = \tfrac1N\sum\limits_{x \in X} F(x)\,.
\end{equation}
The embeddings -- and by extension also the templates -- are compared via a dedicated similarity function $S$, typically cosine \cite{wang2018cosface}:
\begin{equation}
    \label{eq:cos}
    S_{cos}(x_g,x_p) = \cos(\varphi_g, \varphi_p) = \frac{\varphi_g\T\varphi_p}{\|\varphi_g\|\cdot\|\varphi_p\|}\,.
\end{equation}
The final decision whether the two templates $X_g$ and $X_p$ came from the same identity is taken by thresholding this similarity score with threshold $\tau$.

For the backbone of the network, different options were developed.
\citet{taigman2014deepface} provided the first deep FR system called DeepFace, which was closely approaching human-level performance.
Subsequently, architectures like residual network (ResNet) \cite{he2016deep, duta2021iresnet} and Vision Transformers \cite{dosovitskiy2020vit} have demonstrated improved discriminability in the facial area.

While traditional softmax loss \cite{parkhi2015deep} is widely used in image classification, it struggles to address the greater variability within samples of the same person and the diversity between samples of different identities.
This limitation becomes more pronounced in deep FR tasks with large samples appearance variations, potentially pointing to an issue in transfer learning, where more discriminative embeddings are required to improve performance.
To address that, \citet{liu2017sphereface} add a margin to softmax loss, which improves the discriminability of embeddings in angular space.
After that, more variants are proposed, \eg{} ArcFace \cite{deng2022arcface}, MagFace \cite{meng2021magface}, or AdaFace \cite{kim2022adaface}.

\subsection{XAI in Face Recognition}

Although deep FR achieves near-perfect performance on well-known public benchmarks \cite{wang2021survey}, the models are often considered black boxes, making it difficult to understand the reasoning behind their predictions \cite{tucci2024explainable}.
This lack of explainability has caused growing concerns about biases in their outputs and has led to a general mistrust of black-box models.
To address these issues, the field of Explainable AI (XAI) \cite{adadi2018peeking} has emerged, focusing on developing methods that make machine learning predictions and decisions explainable to humans.
The convergence of XAI and FR represents a critical frontier, as researchers want to overcome challenges such as variations in illumination, occlusions, and pose, which exacerbate the difficulty of FR systems \cite{tucci2024explainable}.
Using visualization techniques is crucial for highlighting potential deficits in deep learning models, as we have previously demonstrated in our work \cite{anonymous}.

For XAI techniques, there are two developed trends.
The first is based on CAM \cite{zhou2016cam} and its variants, such as Grad-CAM \cite{selvaraju2017gradcam}, Grad-CAM++ \cite{chattopadhay2018grad-cam++}, using network gradients from the output to the feature map.
CAM techniques are traditionally designed for categorical classifiers in convolutional networks to highlight the contribution of separate input locations for the prediction of a certain target class $t$.
These methods estimate the activation at a given spatial location $k$ by computing a weighted average over the feature map $f^c[k]$, an internal representation of the image in the network containing coarsely localized information:
\begin{equation}
  \label{eq:cam}
  A_t[k] = \sum_{c} \alpha_t^c[k]\cdot f^c[k]
\end{equation}
where $\alpha_t^c$ represents the weight for channel $c$ when classifying class $t$.
Usually, gradient-based CAM techniques compute these weights by backpropagating the logit score $z_t$ (before the softmax) to the feature map:
\begin{equation}
  \label{eq:gradient}
  \alpha_t^c[k] = \frac{\partial z_t}{\partial f^c[k]}
\end{equation}
and computing some aggregate of these across locations.
This process highlights the regions in the input image that are most relevant for predicting the target class.
The exact aggregate depends on or rather defines the applied technique.
For example, Grad-CAM \cite{selvaraju2017gradcam} averages across all $K$ locations in the feature map to compute a channel weight:
\begin{equation}
  \label{eq:gradcam-activation}
  A_t[k] = \max \biggl\{0, \sum_{c} \frac{\sum_{k'} \alpha_t^c[k']}K \cdot f^c[k]\biggr\}
\end{equation}
whereas HiResCAM \cite{draelos2020hirescam} applies the weight directly:
\begin{equation}
  \label{eq:hirescam-activation}
  A_t[k] = \max \Bigl\{0, \sum_{c}  \alpha_t^c[k] \cdot f^c[k]\Bigr\}
\end{equation}
In any case, the created attribution map $A_t$, which is originally in the size of the output of the last convolutional layer (with location index $k$), is typically rescaled to the input image dimensions using bilinear interpolation (with pixel index $d$), and divided by the maximum activation to be in range $[0,1]$:
\begin{align}
  \label{eq:normalization}
  \tilde A_t &= \text{Interp}(A_t) & \hat A_t[d] = \frac{\tilde A_t[d]}{\max\limits_{d'}\tilde A_t[d']}
\end{align}

Another recent trend of XAI techniques, perturbation-based methods, provides "black-box" explanations for image processing tasks.
This kind of methods introduces various perturbations to generate a saliency map, without the need for model gradients, resulting in visually explainable outcomes \cite{lu2024corrrise}.
\citet{knoche2023explainable} provide a model-agnostic explanation method (xFace) by implementing different types of masks into input image pairs to visualize the deviation between a non-occluded and an occluded image.
In this way, they indicate the similar and dissimilar areas of the faces.
At the same time, \citet{mery2022black-box} introduce MinPlus, assessing how recognition probabilities change when parts of an image are perturbed, creating interpretable and stable saliency maps.
\citet{lu2024corrrise} provide the explainable Correlation-based Randomized Input Sampling for Explanation (CorrRISE) framework to generate a similarity map and dissimilarity map given image pairs.
Compared with CAM methods, these perturbation-based methods can be applied to closed-source models without requiring access to the model's internal mechanisms, but require selecting hyperparameters and take more time and resources since they generate hundreds of perturbed images for visualization.

\subsection{Evaluation of XAI Techniques}
Model explainability is primarily evaluated by humans in the past \cite{zhang2018topdown}.
Explainability, in this context, serves as an interface between humans and decision-making systems, providing both a faithful representation of the system’s reasoning and an interpretation that is comprehensible to users \cite{tucci2024explainable}.
However, involving humans in the evaluation process leads to inconsistent results that do not scale.

Therefore, automatic evaluation methods are proposed.
For evaluating XAI techniques for image classification, \citet{petsiuk2018rise} introduce two automated metrics, \emph{Deletion} and \emph{Insertion}, which quantify the change in output classification probability following the removal or addition of prominent pixels from the input image.
\citet{lu2024corrrise} propose updated Deletion and Insertion metrics to measure the change in the accuracy after modifying the input image according to the saliency maps generated by the explanation method.
By iteratively suppressing the least significant pixels in the image sorted according to a saliency map, \citet{castanon2018visualizing} measure the visualized discriminative characteristics in FR.
However, this method lacks the precision necessary to distinguish between effective explanation techniques \cite{yin2019interpretable}.
Finally, none of these methods is designed for and can be applied to assessing similarities of attribution maps from image pairs, let alone pairs of templates.

\section{Methodology}

\subsection{Grad-CAM for Image-based Face Recognition}
To design a way to extend gradient-based CAM techniques to FR, we need to understand the purpose of such techniques.
The basic interpretation of this gradient from \eqref{eq:gradient} is: At which locations $k$ would the feature map need to be changed most in order to increase the probability that class $t$ is predicted?
In the case of face verification, this question turns into: At which locations would the feature map need to be changed in order to increase the similarity between $x_g$ and $x_p$?
A straightforward extension of these CAM techniques to visualize the attribution map $A_g$ for the galley $x_g$ and $A_p$ for the probe $x_p$ in a cosine-based system is:
\begin{equation}
  \label{eq:cosgrad}
  \alpha_i^c[k] = \frac{\partial \cos(\varphi_g,\varphi_p)}{\partial f^c_i[k]} \quad i \in \{g,p\},
\end{equation}
where $f^c_g$ and $f^c_p$ represent the feature map at channel $c$ extracted from gallery $x_g$ or probe $x_p$, respectively.

Taking a closer look into the definition of the cosine similarity in \eqref{eq:cos}, there are two ways to increase the cosine similarity, and both of them will be incorporated into the final gradient computation in \eqref{eq:cosgrad}.
On one hand, the probe embeddings $\varphi_p$ align more closely to the gallery embeddings $\varphi_g$, \ie, by increasing their correlation measured via the dot product $S_{dot} = \varphi_g\T\varphi_p$ as discussed by \citet{zhu2021visual}.
Such gradient tells us, which parts of the probe face are the most similar to the gallery face.
On the other hand, the similarity can be increased by reducing the length of the probe embeddings $\|\varphi_p\|$ in the denominator of \eqref{eq:cos}.
This part of the gradient only considers generic information about the image, and reducing the length of the most important embedding elements will rather show which parts of the face are \emph{not to be considered}.

Since we only want the first part to be included in the gradient, we simply use $S_{dot}$.
Note that the total attribution map $A_p$ can still be influenced by the absolute value of the norm of the probe embeddings $\|\varphi_p\|$.
Due to the renormalization \eqref{eq:normalization}, such effects might be attenuated.
In our practical implementation we use a stop-gradient method to remove the gradient that flows through the normalization term, though we find little difference to applying $S_{dot}$.



\subsection{Evaluation}
Most automatic evaluation mechanisms of XAI techniques rely on specific regions of the input image where activation is expected, where such regions are typically defined by human experts \cite{anonymous,zhu2021visual}.
For specific tasks such as object detection \cite{zhu2021visual} or facial attribute classification \cite{anonymous}, the definition of such regions is plausible.
For recognizing faces, however, it is difficult to define such regions of interest, especially since faces are aligned and usually cover most of the image.
While human experts such as super-recognizers \cite{russell2009superrecognizers} would be able to determine which parts of the face are most important, such regions are identity-specific, and the definition of such regions does not scale to larger datasets.

Fortunately, for each comparison, we obtain two attribution maps $A_g$ and $A_p$.
Our hypothesis is that both attribution maps highlight similar areas, which indicates that the same region of the face is used for the comparison.
Also, we expect the attributions $A_g$ and $A_p$ to be more similar when both gallery and probe come from the same identity, as when they come from different identities.
Therefore, we design a metric to evaluate the similarity of $A_g$ and $A_p$ by comparing the overlapping areas of these attribution maps.
Since such maps can have different amounts of attributions, we normalize the maps beforehand, arriving at:
\begin{equation}
  \label{eq:eval-corr}
  Corr(\hat A_g, \hat A_p) = \sum\limits_d \frac{\hat A_g[d] \cdot \hat A_p[d]}{\|\hat A_g\|\cdot\|\hat A_p\|}
\end{equation}
where $d$ iterates over all pixels of the attribution map, and $\|\hat A_i\|$ corresponds to the Euclidean norm of the flattened attribution map, which turns this metric into the cosine between the flattened attribution maps.

\subsection{Feature Map Visualization}

CAM methods generate explanations by backpropagating from the output layer to a chosen feature map, which in our case is the final map $f^c$ as used in \eqref{eq:features} and then resizing the resulting activation map to the input resolution.
While this highlights \emph{which regions of the feature map} influence the final decision, it does not directly explain \emph{how the input image} gives rise to the internal representation itself.
To visualize the relationship between input pixels $x$ and feature map $f^c$ more explicitly, we adapt Layerwise Origin-Target Synthesis (LOTS) \cite{rozsa2017lots} as an explanation technique.

Originally, LOTS is designed for adversarial attacks, which perturb an input $x$ so that its internal representation $f(x)$ approaches a chosen target $t$ that is in the same shape as $f(x)$.
This is achieved by backpropagating the Euclidean distance between feature and target to the input:
\begin{equation}
  \label{eq:lots}
  \bar x = x - \eta \frac{\partial \big\| f(x) - t \big\|^2}{\partial x},
\end{equation}
LOTS is applied iteratively with small step size $\eta$, after normalizing the gradient by its maximum absolute value.

In our adaptation, we select the final feature map $f\in\mathbb R^{2048\times7\times7}$ of the residual networks as our feature layer, which is the same layer as used by CAM in \eqref{eq:cosgrad}.
For each of the $K=49$ locations, we obtain a separate attribution map $\bar x_k$ by setting the target $t$ of this location to 0, and to the original feature map otherwise:
\begin{equation}
\label{eq:lots-map}
t^c[k] =
\begin{cases}
0, & k=k'\\
f^c[k'], & \text{otherwise}
\end{cases} \quad 1\leq k,k'\leq K\,.
\end{equation}
We iteratively update the input $\bar x_k$ so that its representation approaches the target $t[k]$.
The resulting perturbation $\Delta x_k = |\bar x_k - x|$ indicates which pixels of the input image must change in order to suppress the activation at location $k$ in the feature map.
We average across color channels in $\Delta x_k$ and apply a Gaussian blur kernel to improve results visually.
Repeating this procedure for all spatial locations yields a set of location-wise heatmaps that explicitly link input pixels to the feature map.

\subsection{Grad-CAM for Template-based Recognition}

Template-based comparison is commonly used in unconstrained FR benchmarks such as IJB-C and in video-based verification scenarios, where multiple images or frames of the same subject are available.
However, in the XAI literature, such template-based comparisons are overlooked.
We therefore extend our framework from single-image to \emph{template-based} comparisons.
Instead of using only one gallery and one probe image in FR, a template is constructed by grouping multiple images of the same identity via \eqref{eq:template}.

For visualization, the dot product $S_{dot}$ is then computed as $S_{dot}(\Phi_g, \Phi_p) = \Phi_g\T \Phi_p$.
In combination with \eqref{eq:cosgrad}, we can define our sample-based weights:
\begin{equation}
\label{eq:tempcospartialgrad}
  \alpha_{i,n}^{c}[k] = \frac{\partial \Phi_g\T \Phi_p}{\partial f_{i,n}^{c}[k]} \quad n\in \{1,\ldots,N\}
\end{equation}
where $n$ indexes a single image from either the gallery or probe template.
Each image produces its own activation map, guided by the shared template similarity.

In CAM methods, each activation map $A_{i,n}$ as computed via \eqref{eq:gradcam-activation} or \eqref{eq:hirescam-activation} is individually normalized to the range $[0,1]$ via \eqref{eq:normalization}.
However, such independent normalization removes the possibility to appraise the contribution of each image for the template.
To address this, we normalize jointly across all activation maps within a template:
\begin{equation}
  \label{eq:norm-template}
  \hat A_{i,n}[k] = \frac{A_{i,n}[k]}{\max\limits_{k',n'}{A_{i,n'}[k']}}
\end{equation}
This template-based normalization enforces a shared scale inside each template and improves the comparability of highlighted regions across images of the same subject.

\section{Experiments}
To separately investigate recognition of faces with occlusions, low resolution, and profile views, we use AR Face \cite{martinez1998arface}, SCface \cite{grgic2011scface} and CFP \cite{sengupta2016cfp}, respectively, as the test data.
In any case, the gallery images are high-quality frontal images, while probe images include these challenges.
In the main paper, we provide a highlight of our experiments, and more results can be found in the supplemental material.

\noindent\textbf{Image-to-Image Comparison}
The AR Face dataset \cite{martinez1998arface} contains variations in occlusions via scarves and sunglasses.
We explore three protocols \cite{pereira20228years}: \texttt{no occlusion}, \texttt{glasses} covering both eyes, and \texttt{scarf} covering the mouth.
The CFP \cite{sengupta2016cfp} dataset consists of frontal faces and profile views with the yaw angle greater than 60 degrees, so that only one side of the face is visible.
We use two default protocols: \texttt{frontal-frontal} (\texttt{FF}) and \texttt{frontal-profile} (\texttt{FP}).
SCface \cite{grgic2011scface} is captured by indoor surveillance cameras.
The three protocols \texttt{close}, \texttt{medium}, and \texttt{far} \cite{wallace2012cross} explore different camera distances and facial image resolutions.

\noindent\textbf{Template Comparison}
We further define protocols on CFP and SCface, including multiple images per identity into probe (and gallery) templates.
For the CFP dataset, the gallery template is constructed from four frontal images, while the probe template consists of two frontal and two profile images.
This setting allows us to investigate the impact of mixing poses within a template.
For SCface, the gallery template is formed by a single high-quality frontal image, whereas the probe template is constructed by mixing images captured from different distances, including each two images from \texttt{close}, \texttt{medium}, and \texttt{far} cameras.
This design evaluates how combining varying qualities within a probe template affects visualization and similarity scoring.

\noindent\textbf{Models and Set-up}
During the experiments, we compare the performance and visualization results of five pre-trained networks, including state-of-the-art \textbf{DaliFace-ResNet100} \cite{robbins2024daliid}, \textbf{ArcFace-ResNet100} \cite{deng2022arcface}, and \textbf{AdaFace-ResNet100} \cite{kim2022adaface}, as well as two smaller network topologies \textbf{AdaFace-ResNet18}, \textbf{AdaFace-ResNet50}.

\subsection{Image-to-Image Comparisons}
\textbf{Visual Results}
\figref{fig:teaser} visualizes exemplary positive and negative pairs from the three datasets, extracted with \textbf{DaliFace-ResNet100}, and examples for all protocols are given in the supplemental material.
When occlusions by glasses are introduced, the activated facial area only focus on the remaining visible features.
This suggests that comparisons primarily rely on shared visible regions.
Particularly, from the gallery sample without occlusions still only the features that are visible in the probe image are included.
Also for SCface, identity-specific regions are extracted from gallery and probe images across all resolutions.
For the CFP dataset, frontal-frontal pairs maintain consistent activation patterns, primarily highlighting central facial regions such as the eyes, nose, and mouth.
In contrast, for frontal-profile pairs, attention shifts to more dispersed or asymmetric regions, indicating the increased difficulty of matching faces when only one side of the face is visible.
Visually overlapping regions are observed for both positive and negative pairs.

\begin{figure}[!t]
    \centering
    \subfloat[AR face]{\label{fig:arface-all}\includegraphics[width=.99\linewidth,trim=30 25 0 50,clip]{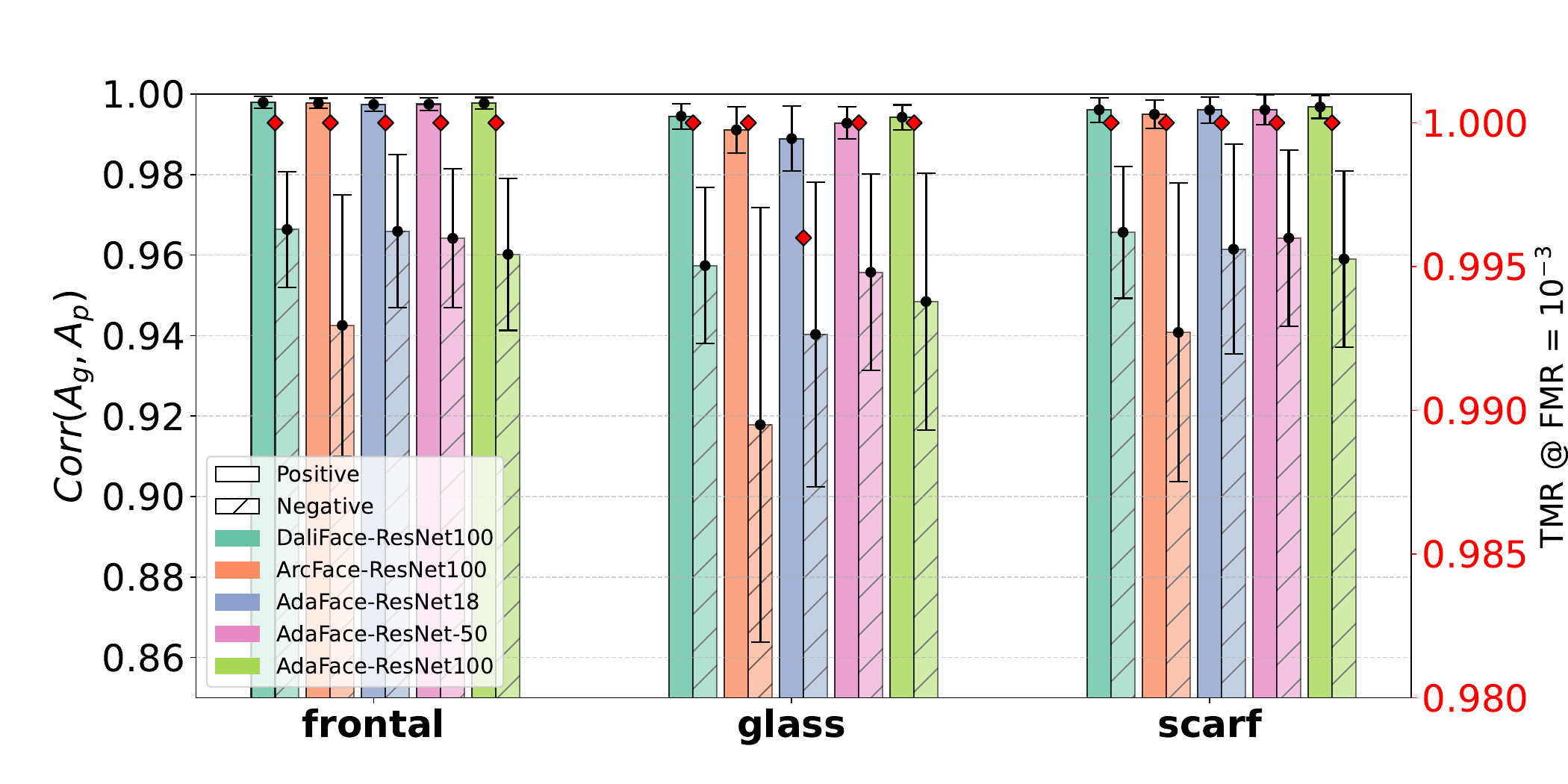}}

    \subfloat[SCFace]{\label{fig:scface-all}\includegraphics[width=.99\linewidth,trim=30 25 0 50,clip]{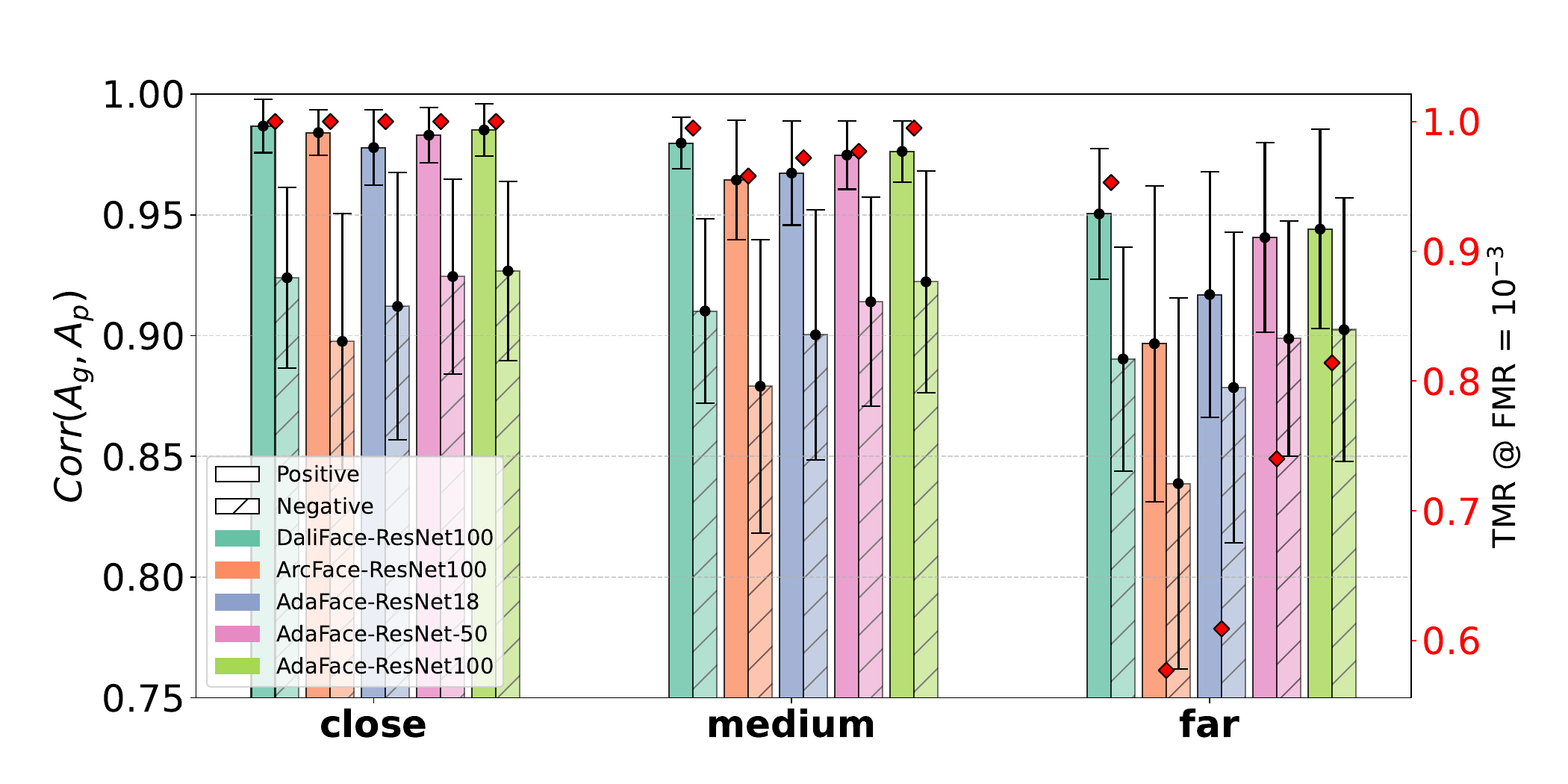}}

    \subfloat[CFP]{\label{fig:cfp-all}\includegraphics[width=.99\linewidth,trim=45 30 10 50,clip]{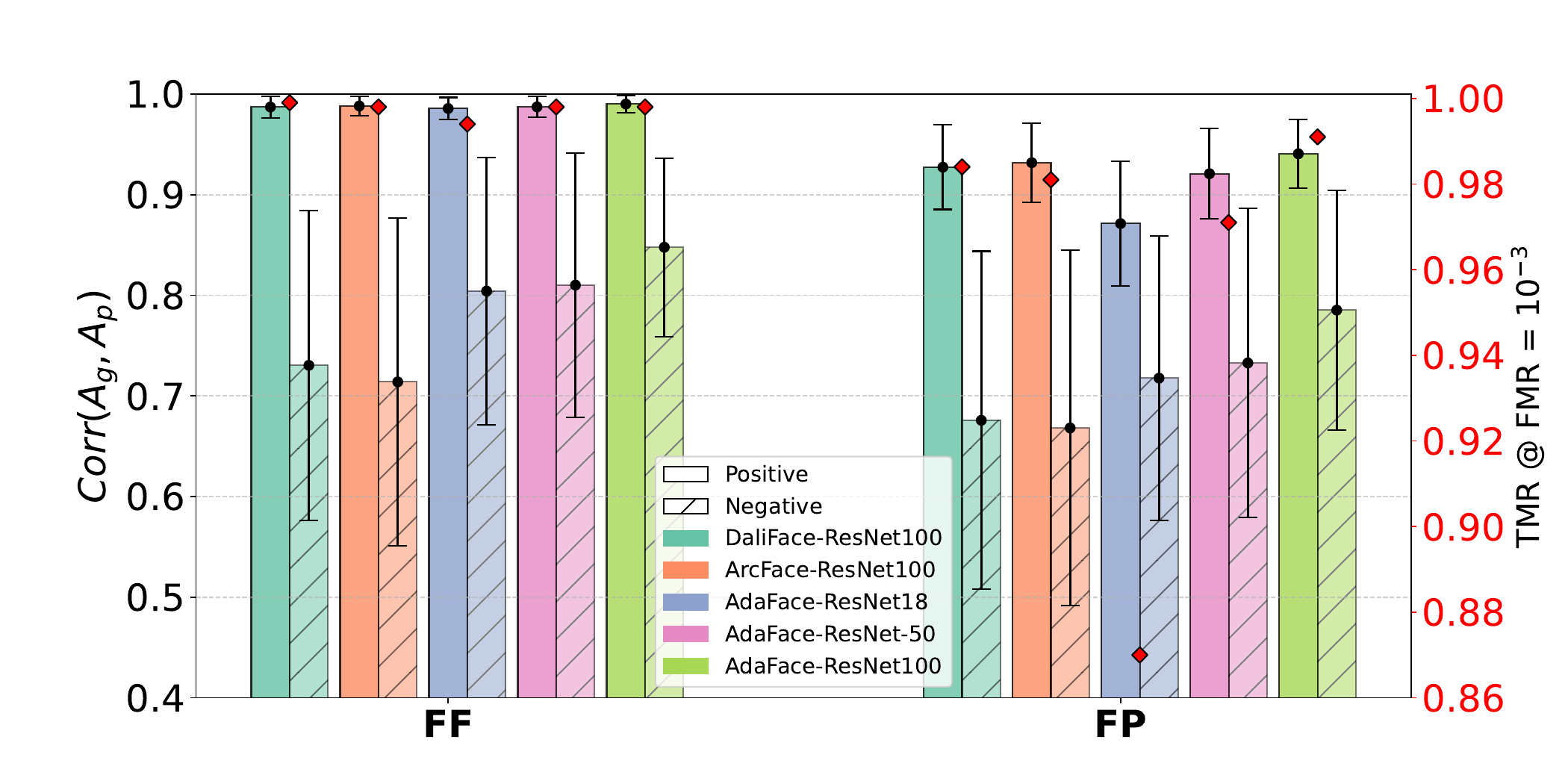}}

    \Caption[fig:correlation]{Correlation Analysis}{
        The figure shows the correlation between attribution maps \eqref{eq:eval-corr} for positive (solid bars) and negative pairs (striped bars) across different datasets and for different pre-trained face recognition networks.
        TMR@FMR $= 10^{-3}$ (red marker) shows the according verification performance.
    }
\end{figure}

\noindent\textbf{Correlation Analysis}
\figref{fig:correlation} shows the distributions of correlations \eqref{eq:eval-corr} between attribution maps $\hat A_g$ and $\hat A_p$ for pairs of gallery and probe images under different conditions.
Additionally, verification performance (TMR@FMR=$10^{-3}$) of the different network topologies on the specific evaluation protocols are provided.
Generally, we observe that the overlap of activation maps for positive pairs is larger than for negative pairs.
Additionally, we find a positive relation between $Corr$ and TMR.
As the difficulty increases both for protocols and datasets, TMR decreases significantly.
At the same time, $Corr$ becomes smaller and more unstable, increasing the variance (error bars) across all networks.

For the occlusions in \subfigref{fig:arface-all}, $Corr$ is generally the highest, indicating that the face comparison relies on highly overlapping facial regions.
For \texttt{far} faces in \subfigref{fig:scface-all}, both $Corr$ and TMR reduce moderately for deeper networks, and much more drastically for smaller networks.
The profile faces in \subfigref{fig:cfp-all} are only evaluated for the large networks, as smaller networks did not perform well on this difficult task.
While the generally lower correlations of frontal-profile comparisons might stem from inaccurate alignment of facial features across poses, in \secref{sec:feature-maps}, we indicate that the same positions in the feature maps can include different locations in the original image.

\begin{figure}[!t]
  \newcommand\img[1]{\includegraphics[width=1.3cm]{#1}}
  \centering
  \begin{tabular}{@{}c@{\,}c@{\,}c@{\,}c@{}}
    \img{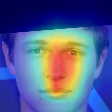} &
    \img{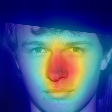} &
    \img{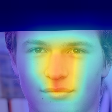} &
    \img{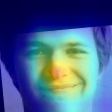} \\[-.5ex]

    \img{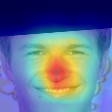} &
    \img{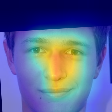} &
    \img{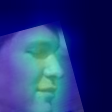} &
    \img{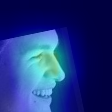}
  \end{tabular}

  \Caption[fig:activations-temp]{Template-to-Template Comparison}{
    This figure repeats the visualizations from \subfigref{fig:template-visualization} with a smaller network, \textbf{AdaFace-ResNet18}.
  }
\end{figure}

\begin{figure}[!b]
  \centering
  \subfloat[CPF]{\label{fig:cfp-temp-pos}
    \includegraphics[width=.48\linewidth]{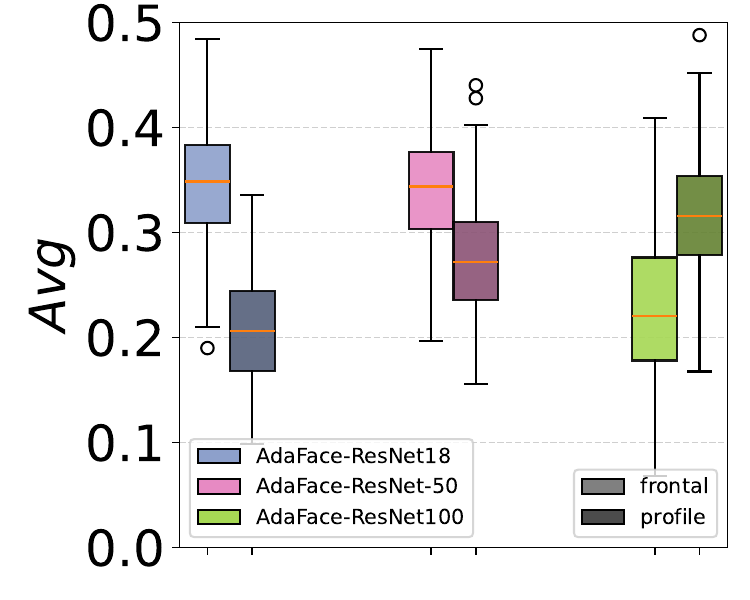}
  }
  \subfloat[SCface]{\label{fig:scface-temp-pos}
    \includegraphics[width=.48\linewidth]{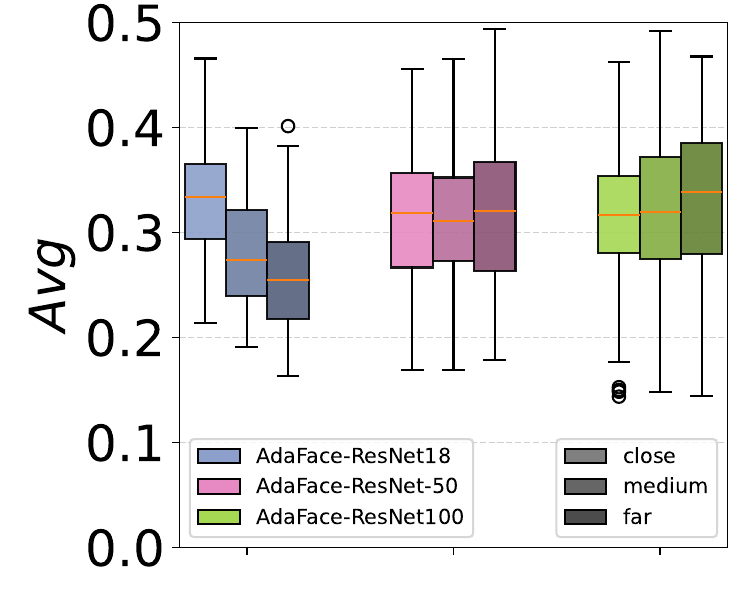}
  }

  \Caption[fig:mean-activations]{Mean Activations in Probe Template}{
    We present the distribution of average activation values across different conditions in probe templates, \subref*{fig:cfp-temp-pos} including frontal and profile faces for CFP and \subref*{fig:scface-temp-pos} for different camera distances of SCface.
  }
\end{figure}

\begin{figure*}[!t]
  \centering
  \subfloat[CFP - \texttt{frontal}]{\label{fig:cfp-temp-frontal}
    \includegraphics[page=1,width=.265\textwidth,trim=0 10 0 0,clip]{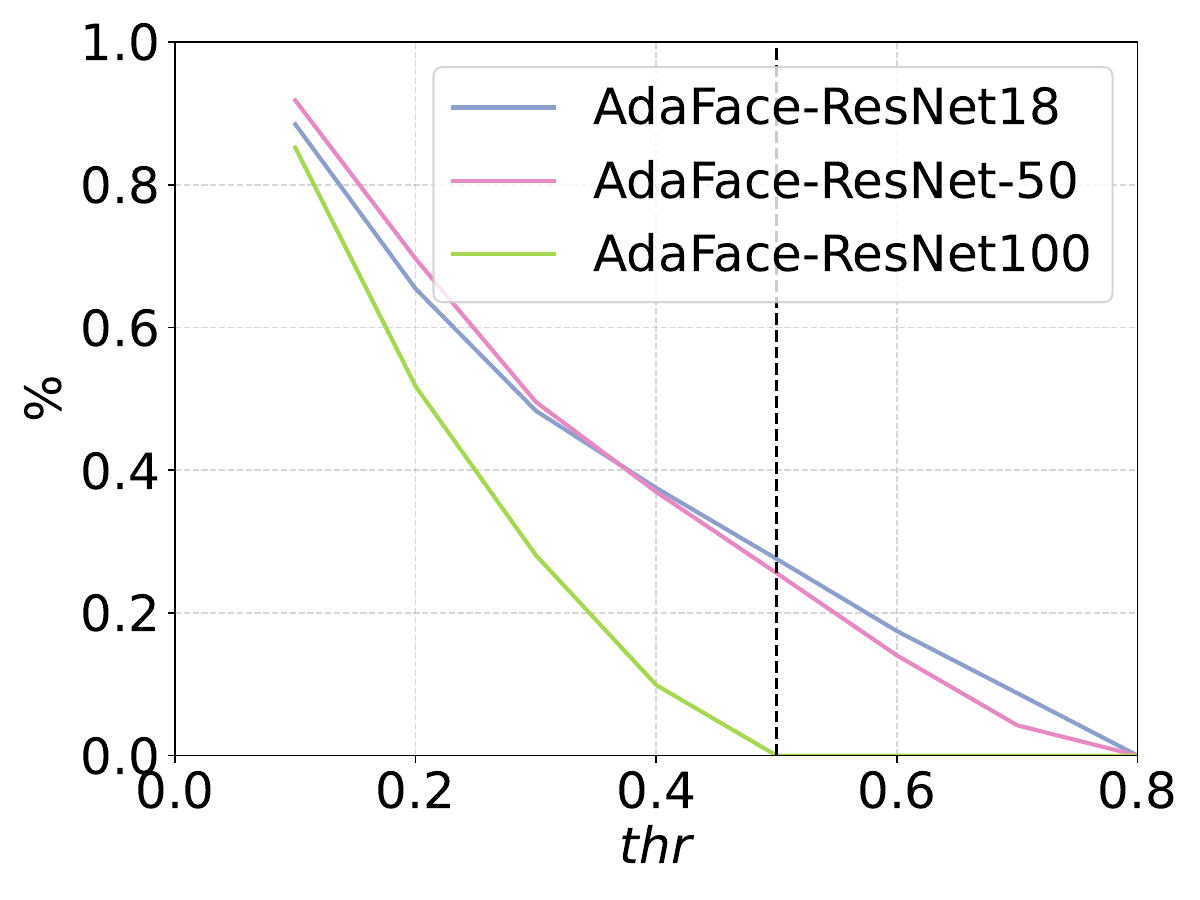}
  }\hspace*{2em}
  \subfloat[CFP - \texttt{profile}]{\label{fig:cfp-temp-profile}
    \includegraphics[page=2,width=.255\textwidth,trim=-20 -20 0 0,clip]{results/pdf/CFP_gal1_vs_probe2.pdf}
  }\\
      \subfloat[SCface - \texttt{close}]{\label{fig:scface-temp-close}
    \includegraphics[page=1,width=.25\textwidth]{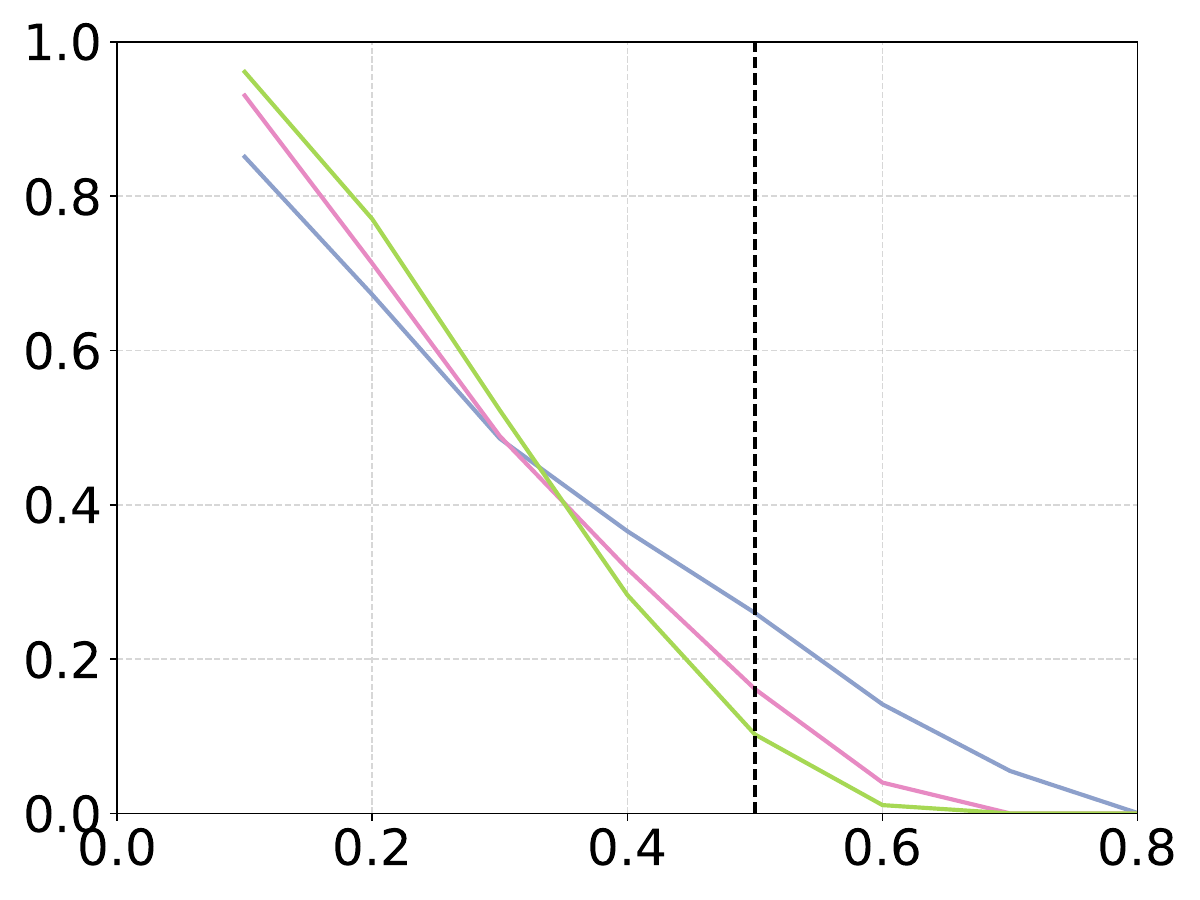}
    }\hspace*{2em}
  \subfloat[SCface - \texttt{medium}]{\label{fig:scface-temp-medium}
    \includegraphics[page=2,width=.25\textwidth]{results/pdf/SCface_gal_vs_probe.pdf}
  }\hspace*{2em}
  \subfloat[SCface - \texttt{far}]{\label{fig:scface-temp-far}
    \includegraphics[page=3,width=.25\textwidth]{results/pdf/SCface_gal_vs_probe.pdf}
    }

    \Caption[fig:template-two-dataset]{Template-based Activation Ratios}{
        The figures illustrate the proportion of activated pixels (y-axis) above a given threshold $\kappa$ (x-axis), averaged across different conditions (\texttt{frontal}, \texttt{profile} in CFP; \texttt{close}, \texttt{medium}, \texttt{far} in SCface), for three networks with varying capacity (\textbf{AdaFace-ResNet18}, \textbf{AdaFace-ResNet50}, \textbf{AdaFace-ResNet100}).}

\end{figure*}

\subsection{Template Comparisons}
\noindent\textbf{Visual Results}
We evaluate the contribution of single elements within a template.
We show one example for the small-scale network \textbf{AdaFace-ResNet18} in \figref{fig:activations-temp}.
As expected, the contribution of the profile faces into the probe template $\Phi_g$ shown in the second row remains low, while the frontal faces show similar activation patterns as in the gallery template in the first row.
However, when performing the same evaluation with the large-scale \textbf{AdaFace-ResNet100} network in \subfigref{fig:template-visualization}, we can observe the opposite behavior.
Though the gallery template only includes frontal faces, the contribution of the profile faces in the probe template is higher than of the frontal faces.
A similar observation can be made when probe templates include faces of different image resolution (see supplemental).

\noindent\textbf{Quantitative Evaluation}
To show whether this trend is consistent across images, we compute the mean value of each activation map in the probe templates, grouped by pose (\texttt{frontal}, \texttt{profile}) for CFP and by camera distance (\texttt{close}, \texttt{medium}, \texttt{far}) for SCface, and evaluated for three different networks with varying complexity.
We display the results in \figref{fig:mean-activations}.
For CFP, the surprising effect stabilizes: the proportion of activation of profile faces increases as the network becomes deeper.
While \textbf{AdaFace-ResNet18} and \textbf{AdaFace-ResNet50} focus mainly on the frontal faces, the contribution of profile faces is much larger for the more complex \textbf{AdaFace-ResNet100}.
For SCface, we can observe a similar trend, as more complex network architectures \textbf{AdaFace-ResNet50} and \textbf{AdaFace-ResNet100} are able to extract as much information from low-resolution as from medium or high resolution, whereas \textbf{AdaFace-ResNet18} focuses on the high-resolution faces within the probe template.

\noindent\textbf{Activated Region}
Since \figref{fig:mean-activations} shows mean activation scores per image, a larger mean can be obtained by a stronger localized activation, or a weaker but more dispersed activation.
For each activation $\hat A_p$, we compute the proportion $r$ of pixels that are activated above a threshold $\kappa$, and we average all images within each condition, such as position or distance.
\figref{fig:template-two-dataset} shows the mean ratio $r$ as a function of $\kappa$ for the three models.
The results indicate that \textbf{AdaFace-ResNet100} consistently produces more compact activation maps, with a steeper drop in $r$ as $\kappa$ increases.
\textbf{AdaFace-ResNet18}, in contrast, maintains higher $r$ at larger thresholds, reflecting broader and less selective activations, while \textbf{AdaFace-ResNet50} lies between these two extremes.
As the pose changes from \subfigref{fig:cfp-temp-frontal} (\texttt{frontal}) to \subfigref{fig:cfp-temp-profile} (\texttt{profile}), or the distance increases from \subfigref{fig:scface-temp-close} (\texttt{close}) to \subfigref{fig:scface-temp-far} (\texttt{far}), all models exhibit less concentrated activations, but the performance gap widens: larger networks remain capable of highlighting localized discriminative regions, whereas smaller ones diffuse attention across larger areas.
These results emphasize that model capacity strongly influences the quality and robustness of template-based visual explanations under challenging surveillance conditions.
Particularly, \textbf{AdaFace-ResNet100} exhibits significantly stronger and more localized responses, suggesting that larger models are better able to exploit the limited visible cues in profile templates.

\section{Discussion}

\subsection{Comparison of CAM techniques}
\figref{fig:diff-cams} shows the visualizations of attribution maps for image-based comparisons when using different CAM techniques.
HiResCAM \cite{draelos2020hirescam} and Element-wise Grad-CAM \cite{gildenblat2021pytorchcam} generate attribution maps that are structured and concentrated on key facial components like the nose, eyes, and mouth, compared to Grad-CAM \cite{selvaraju2017gradcam} and Grad-CAM++ \cite{chattopadhay2018grad-cam++}, which tend to be broader and less localized, covering large regions of the face and the background.
This observation is consistent with the $Corr$ scores, where HiResCAM and Elementwise Grad-CAM consistently yield higher correlation scores (0.998, 0.999) for positive pairs.
Apparently, summing over all feature map locations to compute per-channel weights for Grad-CAM in \eqref{eq:gradcam-activation} interferes with the definition of ResNets for face recognition, where the feature map is flattened and not average-pooled to feed the embedding layer in \eqref{eq:features}.
This explains lower $Corr$ scores for Grad-CAM.
This aligns with the quantitative trend observed in the supplemental,  where Grad-CAM shows a larger performance drop on the $Corr$ score when occlusion is introduced (\texttt{glass} and \texttt{scarf} protocols).

\begin{figure}[!t]
  \centering
  \newcommand\img[1]{\includegraphics[width=1.3cm]{#1}}
  \subfloat[Grad-CAM]{\label{fig:arface-grad-cam}
  \begin{tabular}{@{}c@{}c@{}}\\[-5ex]
      \multicolumn{2}{c}{\footnotesize$Corr = 0.969$} \\
      \img{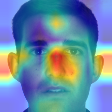} &
      \img{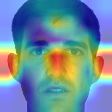} \\[-0.5ex]
      \img{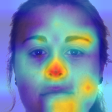} &
      \img{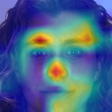} \\
      \multicolumn{2}{c}{\footnotesize$Corr = 0.796$} \\[-.5ex]
  \end{tabular}}
  \subfloat[HiResCAM]{\label{fig:arface-hires}\vspace*{-2ex}
    \begin{tabular}{@{}c@{}c@{\,}c@{}c@{\,}c@{}c@{}}\\[-5ex]
      \multicolumn{2}{c}{\footnotesize$Corr = 0.998$} \\
      \img{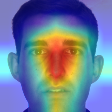} &
      \img{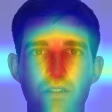} & \\[-.5ex]

      \img{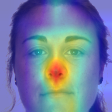} &
      \img{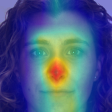}\\
      \multicolumn{2}{c}{\footnotesize$Corr = 0.966$} \\[-.5ex]
    \end{tabular}}

  \subfloat[Grad-CAM++]{\label{fig:arface-grad-cam_plus}
    \begin{tabular}{@{}c@{}c@{\,}c@{}c@{\,}c@{}c@{}}
      \multicolumn{2}{c}{\footnotesize$Corr = 0.971$} \\
      \img{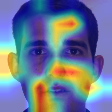} &
      \img{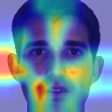} & \\[-.5ex]

      \img{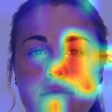} &
      \img{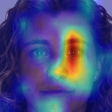}\\
      \multicolumn{2}{c}{\footnotesize$Corr = 0.661$} \\[-.5ex]

    \end{tabular}}
  \subfloat[Elementwise]{\label{fig:arface-elementwise-cam}
    \begin{tabular}{@{}c@{}c@{\,}c@{}c@{\,}c@{}c@{}}
      \multicolumn{2}{c}{\footnotesize$Corr = 0.999$} \\
      \img{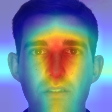} &
      \img{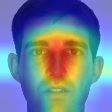} & \\[-.5ex]

      \img{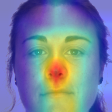} &
      \img{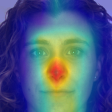}\\
      \multicolumn{2}{c}{\footnotesize$Corr = 0.994$} \\[-.5ex]

    \end{tabular}}

\Caption[fig:diff-cams]{CAM Visualizations}{
  This figure presents attribution maps generated by incorporating \eqref{eq:cosgrad} into different Class Activation Mapping techniques.
  Each method is applied to both positive pairs (first row) and negative pairs (second row), highlighting different facial regions during similarity computation.
  We also report average correlation (see supplemental material).
}

\end{figure}

\subsection{Comparison of Feature maps}
\label{sec:feature-maps}
Finally, we check the pixel region that is captured in different locations of the feature map for one frontal and one profile face by two networks \textbf{AdaFace-ResNet18} and \textbf{AdaFace-ResNet100}.
We present three locations in \figref{fig:lots-fm}, and the complete set of 49 locations in the supplemental material.
For \textbf{AdaFace-ResNet18}, the influential input pixels are concentrating on a narrow region close to the location in the feature map.
In contrast, the feature map of \textbf{AdaFace-ResNet100} is influenced by larger regions, more focused on facial features.
For example, the center images in \figref{fig:lots-fm} show the activations from the left eye regions.
While \textbf{AdaFace-ResNet18} is not able to extract meaningful information from the profile face at this location, \textbf{AdaFace-ResNet100} makes use of some information from the left eye, which is actually in the center of the profile image.

These findings support the use of $Corr$ evaluation metric for profile faces, since similar semantic regions are captured for similar locations within the feature map.
Also, this underlines the limitations of CAM, which often produces blurred activations influenced by neighboring regions rather than isolating precise feature-to-input relationships.










\begin{figure}[!t]
  \newcommand\img[1]{\includegraphics[width=1.3cm]{#1}}
  \centering
    \begin{tabular}{@{}c@{}c@{}c@{\,}c@{}c@{}c@{}}
      \img{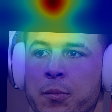} &
      \img{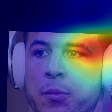} &
      \img{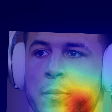} &

      \img{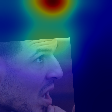} &
      \img{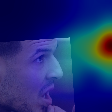} &
      \img{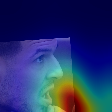} \\[-.1ex]

      \img{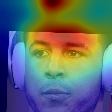} &
      \img{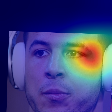} &
      \img{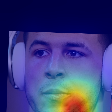}&

      \img{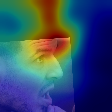} &
      \img{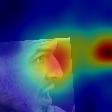} &
      \img{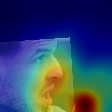}

    \end{tabular}

  \Caption[fig:lots-fm]{Feature Map Visualization}{
    This figure shows LOTS visualizations of three feature map locations for frontal (left) and profile faces (right) with \textbf{AdaFace-ResNet18} (top) and \textbf{AdaFace-ResNet100} (bottom).
  }

\end{figure}

\section{Conclusion}
In this paper, we investigated the interpretability of deep face recognition models by extending CAM techniques to cosine-based similarity computations between images and face templates.
Our image-based experiments across multiple state-of-the-art models (DaliFace, ArcFace, and AdaFace) revealed that FR networks consistently focus on the same or partially overlapping facial regions when computing similarity scores between two faces, regardless of the presence of occlusions, pose variations, or changes in image quality.
Through visual and quantitative analysis, we demonstrated that better-performing networks exhibit more structured and stable activation patterns, reinforcing the connection between model performance and visualization quality.
We used the $Corr$ to compute the correlation between activation maps as a reliable way to quantify the overlap and consistency of activation regions across different image pairs.
Additionally, by combining faces captured in several conditions into one probe template, we showed that large-scale networks can exploit more information from profile and low-quality images.

We also showed that the selection of a proper variant of Gard-CAM, such as HiResCAM, that is tailored to the specifics of FR networks is required to provide reliable attribution maps.
Furthermore, we indicated that information contained in the feature maps are not very localized, especially for deeper networks.
These insights highlight the importance of explainability in deep FR systems, offering a foundation for future work in interpretable face verification.

Future research directions include extending explainability techniques to Transformer-based FR networks, for which CAM techniques are not applicable.
This might include the extension of our method to perturbation-based XAI techniques.
Finally, exploring feature-space visualizations beyond activation maps shall provide insights into how FR systems extract embeddings from faces.

{
\small
\bibliographystyle{ieeenat_fullname}
\bibliography{texfiles/References,texfiles/Publications}
}

\cleardoublepage

{\Large\bf\centering Supplemental Material\\[2ex]}

In the main paper, due to space limitations, we only provide a concise introduction to the datasets and experimental setup.
Here, we present a more detailed description of these aspects, including datasets, evaluation protocols, and implementation details.
In addition, we include extended experimental results and visualizations that complement the main text.
These additional results are intended to provide stronger evidence for our analysis and to further support the claims made in the paper.

\section{Datasets and Set-up}
We use AR Face \cite{martinez1998arface}, SCface \cite{grgic2011scface} and CFP \cite{sengupta2016cfp} as the test data.
In any case, the gallery images are high-quality frontal images, while probe images include various challenges.

\noindent\textbf{Occlusions:} The AR Face dataset contains variations in occlusions via scarves and sunglasses.
To systematically analyze how partial occlusions impact the visualization of similarity scores, we explore three evaluation protocols from the literature \cite{pereira20228years}: \texttt{frontal}, \texttt{glass}, and \texttt{scarf}.
In each protocol, the probe images fall into one of three categories: frontal (no occlusion), wearing large sunglasses that cover both eyes, or wearing a scarf that covers the entire mouth region.

\noindent\textbf{Pose:} The CFP dataset consists of celebrity images captured in both frontal and profile views \cite{sengupta2016cfp}.
The profile images feature a yaw angle greater than 60 degrees, so that only one side of the face is visible.
To analyze face recognition performance under these conditions, we use two default evaluation protocols: \texttt{frontal-frontal} (\texttt{FF}) and \texttt{frontal-profile} (\texttt{FP}).

\noindent\textbf{Image Resolutions:} SCface \cite{grgic2011scface} is designed for indoor surveillance evaluations, where images are captured by five video surveillance cameras of different qualities that are installed slightly above the head position, in three distances of the subjects from the cameras.
The three protocols \texttt{close}, \texttt{medium}, and \texttt{far} are taken from \cite{wallace2012cross} and evaluate the performance on different camera distances and face sizes.

\noindent\textbf{Template Protocol:} To evaluate our method under template-based comparisons, we further define protocols on CFP and SCface.
For the CFP dataset, each template contains four images.
The gallery template is constructed from four frontal images, while the probe template consists of two frontal and two profile images.
This setting allows us to investigate the impact of mixing poses within a template.

For SCface, the gallery template is formed by a single high-quality frontal image, and the probe template is constructed by mixing images captured from different distances.
Specifically, we include two images from the \texttt{close}, two from the \texttt{medium}, and two from the \texttt{far} cameras.
This design evaluates how combining varying qualities and distances within a probe template affects visualization and similarity scoring.

\begin{figure}[!t]
  \newcommand\img[1]{\includegraphics[width=1.3cm]{#1}}
  \centering
  \subfloat[Occlusions in AR face: None, Sunglasses, Scarf]{\label{fig:arface-visualization}
    \begin{tabular}{@{}c@{}c@{\,}c@{}c@{\,}c@{}c@{}}
      \img{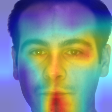} &
      \img{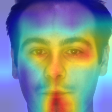} &

      \img{images/ARface/glass_cos_pos_4_g} &
      \img{images/ARface/glass_cos_pos_4_p} &

      \img{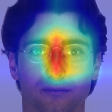} &
      \img{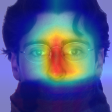}\\[-.5ex]

      \img{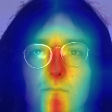} &
      \img{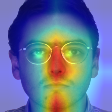} &

      \img{images/ARface/glass_cos_neg_5_g} &
      \img{images/ARface/glass_cos_neg_5_p} &

      \img{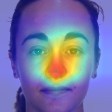} &
      \img{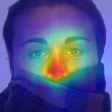}

    \end{tabular}}

  \subfloat[Distances in SCface: Close, Medium, Far]{\label{fig:scface-visualization}
    \begin{tabular}{@{}c@{}c@{\,}c@{}c@{\,}c@{}c@{}}

      \img{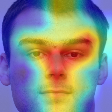} &
      \img{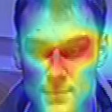} &

      \img{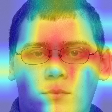} &
      \img{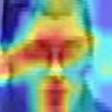} &

      \img{images/SCface/far_pos_155_g} &
      \img{images/SCface/far_pos_155_p} \\[-.5ex]

      \img{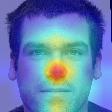} &
      \img{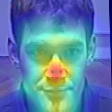} &

      \img{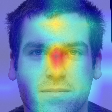} &
      \img{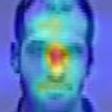} &

      \img{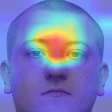} &
      \img{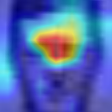}
    \end{tabular}}

  \subfloat[Poses in CFP: Frontal-Frontal, Frontal-Profile]{\label{fig:cfp-visualization}
    \parbox{.48\textwidth}{\centering
    \begin{tabular}{@{}c@{}c@{\,}c@{}c@{}}
      \img{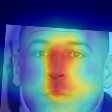} &
      \img{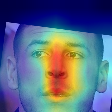} &
      \img{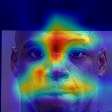} &
      \img{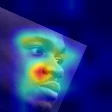} \\[-.5ex]

      \img{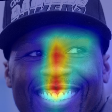} &
      \img{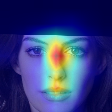} &
      \img{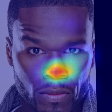} &
      \img{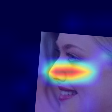}


    \end{tabular}}}

  \Caption[fig:activations]{Positive vs. Negative Comparisons}{
    This figure shows examples of the differences in HiResCAM attribution maps between positive pairs in the top row, and negative pairs in the bottom row, with variations in \subref*{fig:arface-visualization} occlusions, \subref*{fig:scface-visualization} face size, and \subref*{fig:cfp-visualization} face pose when using a network (\textbf{DaliFace-ResNet100}) that can handle all these variations.
    For positive pairs, we observe a large overlap between gallery and probe attributions.
    For negative pairs, the overlap is similarly high, indicating that differences in the same facial regions are exploited to define dissimilarities. Activated areas differ between identities and depend on the visibility of regions.
    }

\end{figure}

\section{Visual Examples}
\subsection{Image-to-Image Comparisons}
In \figref{fig:activations}, we present exemplary positive and negative pairs from all protocols of ARFace, SCface, and CFP, visualized with \textbf{DaliFace-ResNet100}.
For ARFace, we observe that when occlusions such as sunglasses or scarves are present, the activated regions shift toward the remaining visible parts of the face.
Even when the gallery image is unoccluded, only the features that are also visible in the probe are emphasized, suggesting that the comparison relies primarily on shared visible regions.

For SCface, discriminative regions are consistently highlighted across different camera distances, although activations appear slightly more dispersed as resolution decreases from \texttt{close} to \texttt{far} views.

In the CFP dataset, \texttt{frontal-frontal} pairs activate central facial features such as the eyes, nose, and mouth, whereas \texttt{frontal-profile} pairs shift attention to more asymmetric regions on the visible side of the face.
Across all datasets, both positive and negative pairs show overlapping activation areas, illustrating that the visual explanations capture shared semantic regions even when identities differ.

\subsection{Template Comparisons}
\begin{figure}[!t]
  \newcommand\img[1]{\includegraphics[width=1.3cm]{#1}}
  \centering
  \subfloat[\textbf{AdaFace-ResNet18}]{\label{fig:scface-temp-r18}
    \parbox{.48\textwidth}{\centering
    \begin{tabular}{@{}c@{}c@{\,}c@{}c@{\,}c@{}c@{}}
      \multicolumn{6}{c}{\img{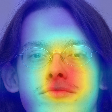}} \\     \img{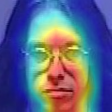} &
      \img{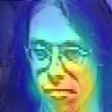} &
      \img{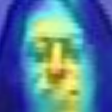} &
      \img{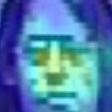}&
      \img{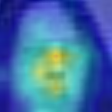}&
      \img{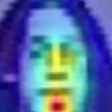}

    \end{tabular}}}

  \subfloat[\textbf{AdaFace-ResNet100}]{\label{fig:scface-temp-r100}
    \parbox{.48\textwidth}{\centering
    \begin{tabular}{@{}c@{}c@{\,}c@{}c@{\,}c@{}c@{}}
      \multicolumn{6}{c}{\img{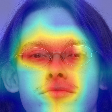}} \\
      \img{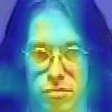} &
      \img{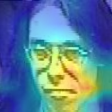} &
      \img{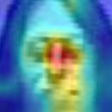} &
      \img{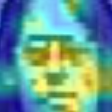} &
      \img{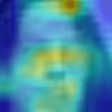} &
      \img{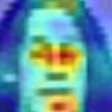}

    \end{tabular}}}

  \Caption[fig:activations-temp-scface]{Template-to-Template Comparison}{
    We show activation maps for \subref*{fig:scface-temp-r18} a small-scale and \subref*{fig:scface-temp-r100} a state-of-the-art deep network topology for template-based comparison.
    The gallery template (top) only includes one frontal, high-quality image, whereas the probe template (bottom) consists of 6 images with different distances with decreasing face size and quality from left to right.
  }

\end{figure}

\figref{fig:activations-temp-scface} presents activation maps from \textbf{AdaFace-ResNet18} and \textbf{AdaFace-ResNet100} when comparing a frontal gallery template with probe templates of mixed distances.
The activation maps reveal that \textbf{AdaFace-ResNet18} in \subfigref{fig:scface-temp-r18} tends to rely heavily on high-resolution, \texttt{close} probe images, producing stronger activations only when clear visual details are available.
As the distance increases, its responses become diffuse and less reliable, indicating limited robustness to low-quality surveillance conditions.

In contrast, \textbf{AdaFace-ResNet100} demonstrates a much higher tolerance to degraded quality in \subfigref{fig:scface-temp-r100}.
Even at \texttt{medium} and \texttt{far} distances, the network produces focused and structured activations on meaningful facial regions, such as the eyes and nose.
This suggests that larger, more complex models are able to exploit subtle cues in low-resolution images, thereby maintaining stable activations across different conditions.
These results highlight the benefit of higher-capacity networks for template-to-template comparisons in challenging surveillance scenarios.

\section{Comparison of CAM techniques}
\label{sec:cam-techniques}

\tabref{tab:eval-diff-cams} provides supporting quantitative evidence to show the different CAM methods.
Both HiResCAM (B) and Element-wise Grad-CAM (D) yield attribution maps that are well-structured and concentrated on key facial regions such as the nose, eyes, and mouth.
This corresponds to higher $Corr$ scores for positive pairs across all occlusion protocols.
By contrast, Grad-CAM (A) and Grad-CAM++ (C) often produce broader activations that include irrelevant background areas, which is reflected in their lower correlation values, especially under occlusions like \texttt{glass} and \texttt{scarf}.

These findings highlight a methodological issue: Grad-CAM computes per-channel weights by summing over all feature map locations, see (6) in the main paper, which conflicts with the ResNet design for FR, where the feature maps are flattened rather than pooled before embedding.
As a result, Grad-CAM shows the steepest performance degradation in occlusion scenarios, reinforcing the advantage of HiResCAM and Element-wise Grad-CAM for more reliable and localized face attribution.

\begin{table}[t]
\Caption[tab:eval-diff-cams]{Evaluation on different CAMs}{
    This table compares the correlations ($Corr$) of pairs of activation maps generated with different Class Activation Mapping (CAM) techniques: Grad-CAM (A), HiResCAM (B), Grad-CAM++ (C), and Elementwise Grad-CAM (D), as evaluated under three occlusion protocols on the ARFace dataset.
  }

     \centering
     \footnotesize
    \begin{tabular}{|l||c||c|c|c|c|}
    \hline
    Protocol & T &  A  &  B & C & D \\
    \hline

    \multirow{2}{*}{\texttt{frontal}}
     & Pos &
     0.969 & 0.998 & 0.971 & 0.999 \\
    & Neg &
    0.796 & 0.966 & 0.661 & 0.994 \\
    \hline   \hline

    \multirow{2}{*}{\texttt{glass}}
     & Pos &
     0.925 & 0.995 & 0.947 & 0.997 \\
    & Neg &
    0.782 & 0.957 & 0.633 & 0.993 \\
    \hline \hline

    \multirow{2}{*}{\texttt{scarf}}
     & Pos &
     0.934 & 0.996 & 0.864 & 0.997 \\
    & Neg &
    0.757 & 0.966 & 0.643 & 0.993 \\
    \hline
    \end{tabular}
\end{table}

\section{Comparison of Feature maps}
\begin{figure*}[p]
  \newcommand\img[1]{\includegraphics[width=0.064\textwidth]{#1}}
  \centering
  \subfloat[\textbf{AdaFace-ResNet18} -- \texttt{frontal}]{\label{fig:cfp-fm-f-r18}
    \begin{tabular}{@{\,}c@{\,}c@{\,}c@{\,}c@{\,}c@{\,}c@{\,}c@{\,}}
      \img{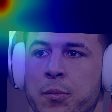} &
      \img{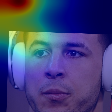} &
      \img{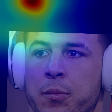} &
      \img{images/CFP/Adaface_ir_18_002_frontal_01_3}&
      \img{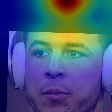}&
      \img{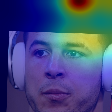}&
      \img{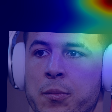}\\[-.5ex]

      \img{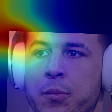} &
      \img{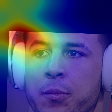} &
      \img{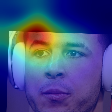} &
      \img{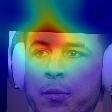}&
      \img{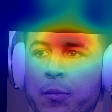}&
      \img{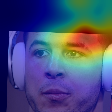}&
      \img{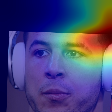}\\[-.5ex]

      \img{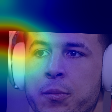} &
      \img{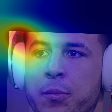} &
      \img{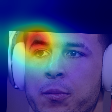} &
      \img{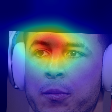}&
      \img{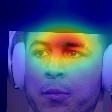}&
      \img{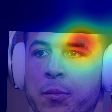}&
      \img{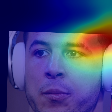}\\[-.5ex]

      \img{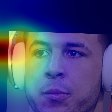} &
      \img{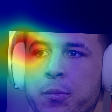} &
      \img{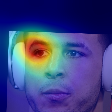} &
      \img{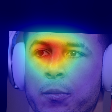}&
      \img{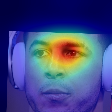}&
      \img{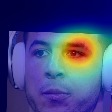}&
      \img{images/CFP/Adaface_ir_18_002_frontal_01_27}\\[-.5ex]

      \img{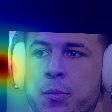} &
      \img{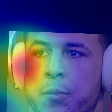} &
      \img{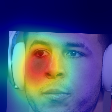} &
      \img{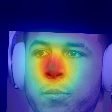}&
      \img{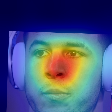}&
      \img{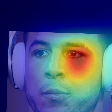}&
      \img{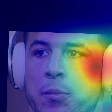}\\[-.5ex]
      \img{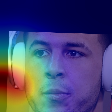} &
      \img{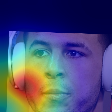} &
      \img{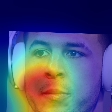} &
      \img{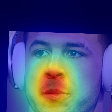}&
      \img{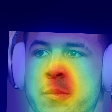}&
      \img{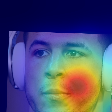}&
      \img{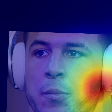}\\[-.5ex]

      \img{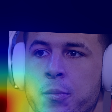} &
      \img{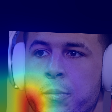} &
      \img{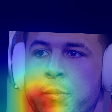} &
      \img{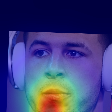}&
      \img{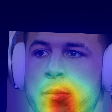}&
      \img{images/CFP/Adaface_ir_18_002_frontal_01_47}&
      \img{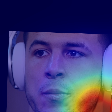}\\[-.5ex]
      \end{tabular}}
      \hspace{.5cm}
  \subfloat[\textbf{AdaFace-ResNet18} -- \texttt{profile}]{\label{fig:cfp-fm-p-r18}
    \begin{tabular}{@{\,}c@{\,}c@{\,}c@{\,}c@{\,}c@{\,}c@{\,}c@{\,}}
      \img{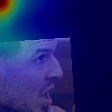} &
      \img{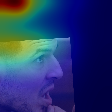} &
      \img{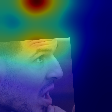} &
      \img{images/CFP/Adaface_ir_18_002_profile_02_3}&
      \img{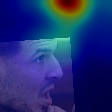}&
      \img{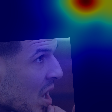}&
      \img{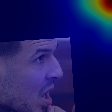}\\[-.5ex]

      \img{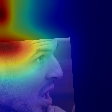} &
      \img{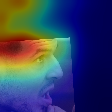} &
      \img{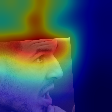} &
      \img{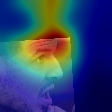}&
      \img{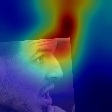}&
      \img{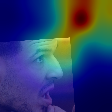}&
      \img{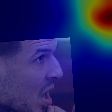}\\[-.5ex]

      \img{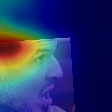} &
      \img{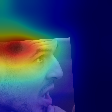} &
      \img{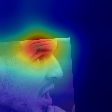} &
      \img{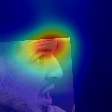}&
      \img{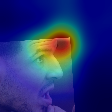}&
      \img{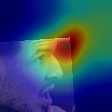}&
      \img{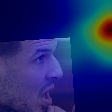}\\[-.5ex]

      \img{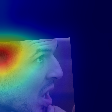} &
      \img{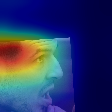} &
      \img{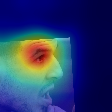} &
      \img{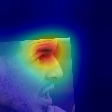}&
      \img{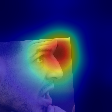}&
      \img{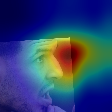}&
      \img{images/CFP/Adaface_ir_18_002_profile_02_27}\\[-.5ex]

      \img{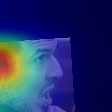} &
      \img{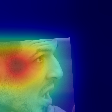} &
      \img{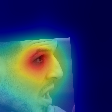} &
      \img{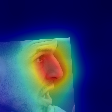}&
      \img{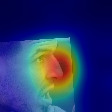}&
      \img{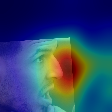}&
      \img{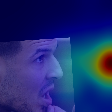}\\[-.5ex]
      \img{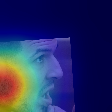} &
      \img{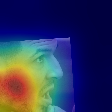} &
      \img{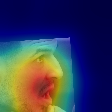} &
      \img{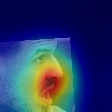}&
      \img{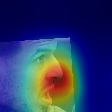}&
      \img{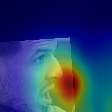}&
      \img{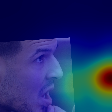}\\[-.5ex]

      \img{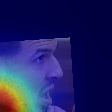} &
      \img{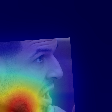} &
      \img{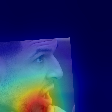} &
      \img{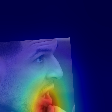}&
      \img{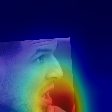}&
      \img{images/CFP/Adaface_ir_18_002_profile_02_47}&
      \img{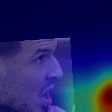}\\[-.5ex]
      \end{tabular}}\\
  \subfloat[\textbf{AdaFace-ResNet100} -- \texttt{frontal}]{\label{fig:cfp-fm-f-r100}
    \begin{tabular}{@{\,}c@{\,}c@{\,}c@{\,}c@{\,}c@{\,}c@{\,}c@{\,}}
      \img{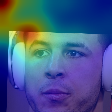} &
      \img{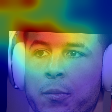} &
      \img{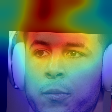} &
      \img{images/CFP/Adaface_ir_101_002_frontal_01_3}&
      \img{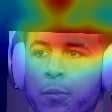}&
      \img{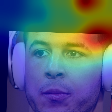}&
      \img{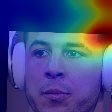}\\[-.5ex]

      \img{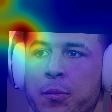} &
      \img{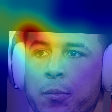} &
      \img{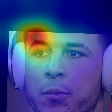} &
      \img{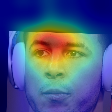}&
      \img{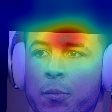}&
      \img{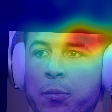}&
      \img{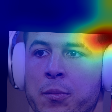}\\[-.5ex]

      \img{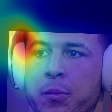} &
      \img{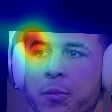} &
      \img{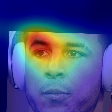} &
      \img{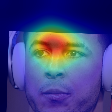}&
      \img{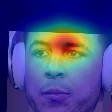}&
      \img{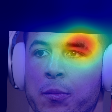}&
      \img{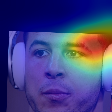}\\[-.5ex]

      \img{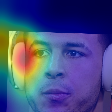} &
      \img{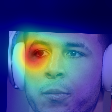} &
      \img{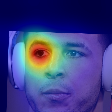} &
      \img{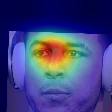}&
      \img{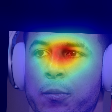}&
      \img{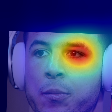}&
      \img{images/CFP/Adaface_ir_101_002_frontal_01_27}\\[-.5ex]

      \img{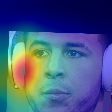} &
      \img{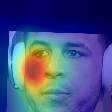} &
      \img{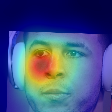} &
      \img{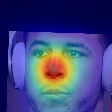}&
      \img{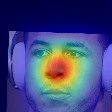}&
      \img{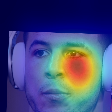}&
      \img{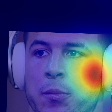}\\[-.5ex]
      \img{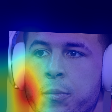} &
      \img{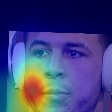} &
      \img{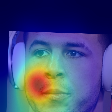} &
      \img{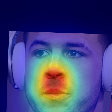}&
      \img{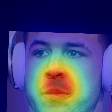}&
      \img{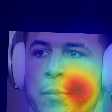}&
      \img{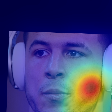}\\[-.5ex]

      \img{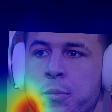} &
      \img{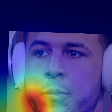} &
      \img{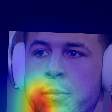} &
      \img{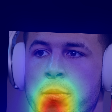}&
      \img{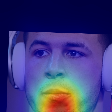}&
      \img{images/CFP/Adaface_ir_101_002_frontal_01_47}&
      \img{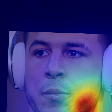}
      \end{tabular}}
    \hspace{.5cm}
  \subfloat[\textbf{AdaFace-ResNet100} -- \texttt{profile}]{\label{fig:cfp-fm-p-r100}
    \begin{tabular}{@{\,}c@{\,}c@{\,}c@{\,}c@{\,}c@{\,}c@{\,}c@{\,}}
      \img{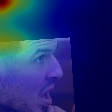} &
      \img{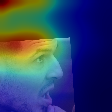} &
      \img{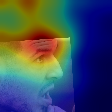} &
      \img{images/CFP/Adaface_ir_101_002_profile_02_3}&
      \img{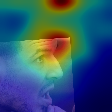}&
      \img{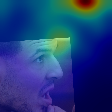}&
      \img{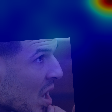}\\[-.5ex]

      \img{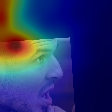} &
      \img{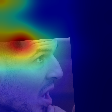} &
      \img{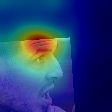} &
      \img{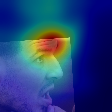}&
      \img{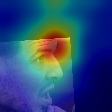}&
      \img{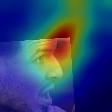}&
      \img{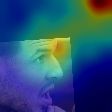}\\[-.5ex]

      \img{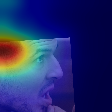} &
      \img{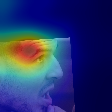} &
      \img{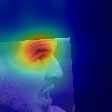} &
      \img{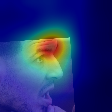}&
      \img{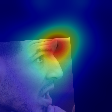}&
      \img{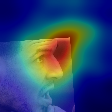}&
      \img{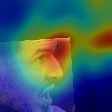}\\[-.5ex]

      \img{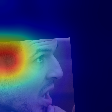} &
      \img{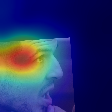} &
      \img{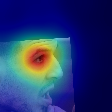} &
      \img{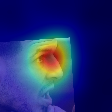}&
      \img{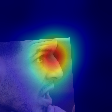}&
      \img{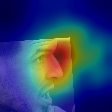}&
      \img{images/CFP/Adaface_ir_101_002_profile_02_27}\\[-.5ex]

      \img{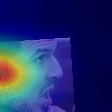} &
      \img{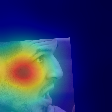} &
      \img{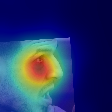} &
      \img{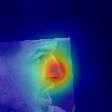}&
      \img{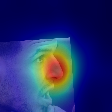}&
      \img{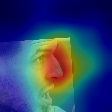}&
      \img{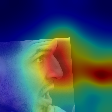}\\[-.5ex]
      \img{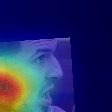} &
      \img{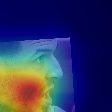} &
      \img{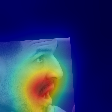} &
      \img{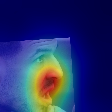}&
      \img{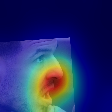}&
      \img{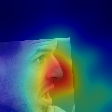}&
      \img{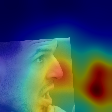}\\[-.5ex]

      \img{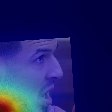} &
      \img{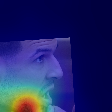} &
      \img{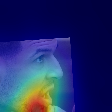} &
      \img{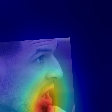}&
      \img{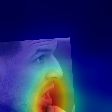}&
      \img{images/CFP/Adaface_ir_101_002_profile_02_47}&
      \img{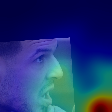}
      \end{tabular}}

  \Caption[fig:activations-fm-all]{Feature Map Visualization}{
    The figure shows our visualizations of the corresponding regions that are activated for all feature map locations in frontal (left) and profile faces (right) with the small-scale \textbf{AdaFace-ResNet18} (top) and the deeper \textbf{AdaFace-ResNet100} networks (bottom).

  }

\end{figure*}

In the main paper, we proposed a method to highlight the contributions of regions in the input pixel space to the feature map.
\figref{fig:activations-fm-all} shows the complete set of $7\times 7$ feature map locations from the final residual block for both frontal and profile faces, across two networks \textbf{AdaFace-ResNet18} and \textbf{AdaFace-ResNet100}.
For the smaller network topology shown in the top of \figref{fig:activations-fm-all}, the highlighted pixels are concentrated in narrow areas close to each feature map location, which often leads to weak or fragmented responses.
This effect is especially visible in profile faces, where the network fails to extract meaningful activations from important regions such as the eyes.
Additionally, the locations in around the border of the image do not look into important pixel locations.

In contrast, \textbf{AdaFace-ResNet100} shows broader and more semantically consistent activations, especially in border regions -- maybe except for the top-right corner in \subfigref{fig:cfp-fm-p-r100}.
When the underlying pixels do not contain useful information, the network learns to concentrate on neighboring locations.
The highlighted regions extend to facial components such as the eyes, nose, and mouth, even in profile conditions where only part of the structure is visible.
These results confirm that larger networks capture richer and more reliable input-to-feature-map relationships, supporting the use of the $Corr$ metric for our evaluation.
More seriously, these visualizations reveal the limitations of all CAM methods, which all assume that activations in the feature map correspond to activations in related regions from the input.
Here, we clearly show that this is not always the case, especially for deeper and more complex network topologies.
We concede, though, that such findings are only valid for network topologies that perform a flattening of the deep feature map, they might not translate to other models that perform global pooling or attention-based averaging operations on the feature map.

Together, our finding from Figure 6 in the main paper, \secref{sec:cam-techniques} in this supplemental material and the visualizations included in \figref{fig:activations-fm-all} provide a clear message.
We strongly suggest other researchers to first understand the properties and requirements of visualization techniques and their interplay with model topologies.
Avoid blindly applying any random visualization technique since conclusions might not be appropriately supported when (implicit) assumptions are violated.

\setcounter{section}{0}

\end{document}